\documentclass[letterpaper, 10 pt, conference]{ieeeconf}   
\IEEEoverridecommandlockouts
\usepackage[utf8]{inputenc}
\usepackage[T1]{fontenc}
\usepackage{amsmath,amssymb,bm}
\usepackage{pifont}   
\usepackage{booktabs,multirow,array}
\usepackage{graphicx}
\usepackage{subcaption}
\usepackage{xcolor}
\renewcommand{\baselinestretch}{0.985} 
\usepackage[stretch=25,shrink=25,tracking=true]{microtype}
\DeclareMicrotypeSet[tracking]{bodytext}{encoding={T1}, size={normalsize,small,footnotesize,scriptsize}}
\usepackage{cite}
\usepackage[colorlinks=true,linkcolor=blue!60!black,citecolor=blue!60!black,urlcolor=blue!60!black]{hyperref}
\usepackage{algorithm,algorithmic}
\let\labelindent\relax   
\usepackage{enumitem}
\setlist{nosep,leftmargin=1.2em}
\graphicspath{{figs/}}

\newcommand{\cmark}{\ding{51}}\newcommand{\xmark}{}
\newcommand{\fitwidth}[1]{\resizebox{\ifdim\width>\linewidth\linewidth\else\width\fi}{!}{#1}}
\newcommand{\R}{\mathbb{R}}
\newcommand{\E}{\mathbb{E}}
\newcommand{\FK}{\mathrm{FK}}
\newcommand{\IK}{f}
\newcommand{\relu}{\operatorname{relu}}
\newcommand{\unit}{\operatorname{unit}}

\newcommand{\Lc}[1]{\mathcal{L}_{\mathrm{#1}}}
\newcommand{\HandX}{Allex}

\title{\LARGE\bf Unifying Fingertip Motion and Joint Posture for Dexterous Hand Retargeting}

\author{Juhan Park$^{1}$, Yeoncheol Jang$^{1}$, Joong-Gil Kim$^{2,3}$, Junha Cha$^{1}$, Hansol Park$^{2}$,\\
Kyungjae Lee$^{1}$, Yong-Jae Kim$^{2,3}$, and Sungjoon Choi$^{1,4,*}$%
\thanks{*: corresponding author. $^{1}$Juhan Park, Yeoncheol Jang, Junha Cha, Kyungjae Lee, and
Sungjoon Choi are with Korea University, Seoul, Korea; 
$^{2}$Joong-Gil Kim, Hansol Park, and Yong-Jae Kim are with the Korea University of Technology and
Education, Cheonan, Korea. $^{3}$Joong-Gil Kim and Yong-Jae Kim are also with WIRobotics, Korea.
$^{4}$Sungjoon Choi is also with RLWRLD, Korea.}%
}

\begin{document}
\maketitle
\thispagestyle{empty}
\pagestyle{empty}

\begin{abstract}
Unsupervised hand retargeting trains a feed-forward map from the operator's hand, 
the leader, to a robot hand, the follower, using geometric objectives alone. 
These objectives constrain fingertip positions but leave the hand posture ambiguous. 
The robot may bend at a different joint from the operator, causing grasps such as 
finger wrapping to fail. Direct joint-angle transfer is also limited by differences 
in the number of actuated joints, joint coupling, and link proportions.
We instead align the hands through joint semantics in a form compatible with 
the follower's structure. Corresponding joints share the same fraction of their 
flexion ranges, pooled onto the joints each finger actuates. A 6-D keypoint captures 
finger bending, while a pinch capture radius considers only detectable contacts. 
This alignment complements the fingertip objectives by determining the otherwise 
unspecified posture while preserving fingertip motion and contact.
Across eight robot hands with four serial and four coupled-joint structures, driven 
by a glove and an optical tracker, our method achieves flexion correlations of 
$0.88$ and $0.91$, compared with $0.47$ and $0.58$ for fingertip-only mapping. 
Direct joint-angle transfer reduces the correlation by $0.14$ and loses one-third 
to one-half of the contact. The method preserves fingertip motion, contact, and 
continuity with one MLP pass per frame and runs live on a bimanual humanoid.

\end{abstract}


\section{Introduction}
\label{sec:intro}
Teleoperation is expensive --- requiring significant operator time for every demonstration --- yet it remains the dominant paradigm for collecting dexterous manipulation data~\cite{handa2020dexpilot,qin2023anyteleop,ding2024bunny,cheng2024opentv}. 
At its centre is kinematic retargeting, the mapping from the operator's hand pose (the leader) to the joint
commands of a robot hand (the follower). The problem is inherently ill-posed: the two hands differ in link
lengths, joint counts and ranges, and often in the number of fingers, so no ground-truth
correspondence exists to learn from. Preserving fingertip positions alone, however, does not
preserve the demonstrated grasp posture. An operator wrapping a hand around a socket holds it
against the middle of the fingers, so a follower that places its fingertips correctly but keeps its
fingers straight has no wrap at all, and the demonstration records a grasp that was never intended.
We build on unsupervised geometric retargeting~\cite{yin2025geort}, a feed-forward map trained from
geometric objectives alone, needing neither paired data nor a per-frame solve.

\begin{figure}[!t]
  \centering
  \includegraphics[width=\linewidth]{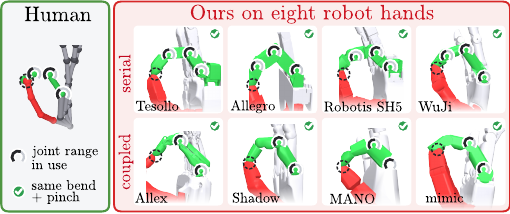}
  \caption{One tracker frame retargeted by ours onto eight hands, serial (top) and with coupled
  joints (bottom): each bends the index where the operator bends it (arcs: fraction of each joint's
  range in use) and closes the pinch.}
  \label{fig:teaser}
\end{figure}

A fingertip objective cannot settle this. It constrains where the fingertip moves, but not how the
joints behind it share the flexion that takes it there. A finger with three actuated flexion
joints reaches the same tip curled in many ways (Fig.~\ref{fig:teaser}, top); one whose distal
joint is driven by its neighbour (Fig.~\ref{fig:teaser}, bottom) has fewer, yet remains
underdetermined for the same reason. The follower's
geometry then chooses the posture rather than the operator, and neighbouring frames may choose
differently. Re-weighting cannot resolve the ambiguity, because the competing postures are
indistinguishable to these objectives.

Joint transfer has the opposite problem: it assumes a correspondence the follower may not possess,
whether it carries angles or the same fraction of each joint's range. A finger with two actuated
flexion joints has no joint to receive the operator's third, and a coupled joint cannot reproduce
independent motion. The two failures fall on opposite structures --- fingertip objectives lose most
on serial hands, joint transfer most on coupled ones (Sec.~\ref{sec:h2r}).

We therefore propose FlexoRT (Flexion-Oriented ReTargeting), which adds supervision at the level
of joint semantics (Fig.~\ref{fig:teaser}). It does not replace the fingertip objectives but supplies what they leave
undetermined, while they keep the tip
motion, the pinches and the workspace coverage they already secure. The central term is a
range-ratio alignment, asking leader and follower joints to use similar fractions of their flexion
ranges. Where joint counts differ, we aggregate the operator's flexion across its three joints and
align the resulting range usage with the joints the follower actuates --- a correspondence the
follower can satisfy by construction (Sec.~\ref{sec:semantic}).

For this supervision to act, the map must observe how the finger is bent, not only where its tip
lies. We therefore replace the 3-D fingertip observation with a 6-D keypoint comprising the
fingertip position and the unit direction of the proximal phalanx, available from the glove and the
optical tracker alike. One inherited objective changes with it. In our setup neither the robot's
fingertip reference points nor the device-reported operator fingertips reach zero separation at a
pinch, so a pull toward zero distance never saturates; a capture radius replaces it with an
attractor wide enough to cover the separation the leader reports, closing the pinch and then
releasing it.

We evaluate on eight robot hands, four serial linkages and four with coupled joints, driven by a
glove and an optical hand tracker, against the four retargeters of Table~\ref{tab:methods}. Across
these structures we show that joint-semantic alignment complements rather than replaces the
geometric objectives: it recovers posture correspondence across both serial and coupled hands,
where fingertip-only and joint-transfer baselines each fail on one structure, while preserving the
fingertip motion and contact they secure; an ablation attributes each effect to one component. 
Finally, we evaluate the method on a bimanual humanoid in three real-time tasks requiring 
both hand posture and contact.

\section{Related Work}
\label{sec:related}
\begin{table}[t]
  \centering\footnotesize\setlength{\tabcolsep}{5pt}
  \caption{Compared retargeters. \emph{Interior}: the finger interior, not only the fingertip, is used.}
  \label{tab:methods}
  \begin{tabular}{lcccc}
    \toprule
    & Optimisation & Learning & Fingertip & Interior \\
    \midrule
    DexPilot~\cite{handa2020dexpilot} & \cmark & \xmark & \cmark & \xmark \\
    DexMV~\cite{qin2022dexmv}         & \cmark & \xmark & \cmark & \cmark \\
    SBR~\cite{malate2026smooth}        & \cmark & \xmark & \cmark & \xmark \\
    GeoRT~\cite{yin2025geort}          & \xmark & \cmark & \cmark & \xmark \\
    \textbf{Ours}                      & \xmark & \cmark & \cmark & \cmark \\
    \bottomrule
  \end{tabular}
\end{table}
\textbf{Joint-space mapping.} Transferring the operator's joint angles to the robot is the oldest
mapping in hand teleoperation~\cite{speeter1992transform}, and scaling each joint by its range of
motion, so that both hands use the same fraction of their travel, is long-standing practice for
hands that are not anthropometric copies~\cite{griffin2000calibration,meattini2022review}. Where the kinematics differ too much for
the joints to correspond at all, the mapping moves to the object the hand holds
instead~\cite{gioioso2013synergies}. Either way it determines the command on its own, from a
correspondence tabulated per hand, and leaves the fingertip where it falls. We match the same
quantity, the fraction of range in use, but not as a mapping: it enters as one objective among the
fingertip terms, on a correspondence read from the follower's kinematic model.

\textbf{Task-space retargeting.} Handa et al.~\cite{handa2020dexpilot} and Qin et
al.~\cite{qin2023anyteleop} solve a per-frame least-squares problem over fingertip task vectors,
and later work adds warm starts~\cite{nava2025mimicone}, learned
residuals~\cite{naughton2024respilot} or further objectives~\cite{xin2026ako}; Qin et
al.~\cite{qin2022dexmv} also match the middle phalanx, starting the solve from the operator's joint
rotations projected onto the robot's joint axes. Such solvers need no training, but each hand needs scaling
constants and per-frame descent lands in different local minima from frame to frame, which Malate
et al.~\cite{malate2026smooth} address with an iCEM sampler and a posture prior at the cost
of a GPU and a few milliseconds per frame. Learning removes the solver: Yin et
al.~\cite{yin2025geort} train a feed-forward map from geometric objectives alone, at one forward
pass per frame and with no labels, but its objectives observe only the fingertip. Prior work
therefore either takes the interior targets from the operator's own
hand~\cite{qin2022dexmv}, which a differently built follower cannot match, or leaves the interior
unsupervised~\cite{yin2025geort}; we supervise it in terms that transfer across structures, the
fraction of each joint's range in use.

\section{Problem Formulation}
\label{sec:problem}

\begin{figure*}[!t]
  \centering
  \includegraphics[width=\textwidth]{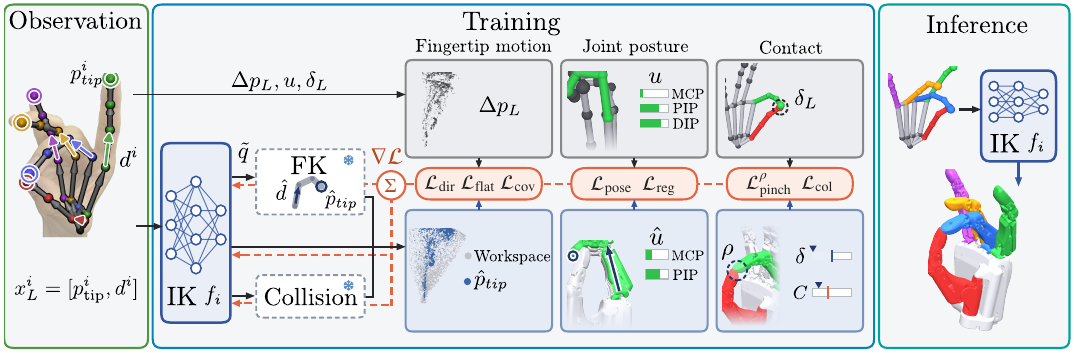}
  \caption{Overview. The IK model receives only the 6-D keypoint $x_L$ and learns without paired data
  through frozen FK and collision models. The leader's fingertip motion, flexion and pinch distance,
  computed from the same capture, enter only the losses; gradients pass through the frozen models to
  the IK model alone (solid arrows: forward pass; dashed, $\nabla$: gradients). At inference, one
  MLP pass per frame.}
  \label{fig:pipeline}
\end{figure*}
Let the leader expose $F$ fingers with keypoints $x_L=(x^1_L,\dots,x^F_L)$ and the follower have
joints $q\in\R^{J}$ with limits $[q^-,q^+]$. We learn a per-finger map
$\tilde q_{\mathcal{J}_i}=\IK_i(x^i_L)$ onto the joints $\mathcal{J}_i$ of finger $i$, without paired data, through a frozen differentiable
forward-kinematics surrogate $\FK_i$ fitted once per follower (Fig.~\ref{fig:pipeline}); every
objective is a function of the leader keypoint, the joints $\tilde q$ and the embedded follower
keypoint $\hat x(x_L)=\FK(\IK(x_L))$; a hat marks the follower's counterpart of a leader
quantity throughout.

All positions are taken in the wrist frame, and the leader's keypoints are aligned to the follower
by a rotation and a scale fitted once per leader and follower between their mean fingertip
positions~\cite{umeyama1991least}. On the leader, $p^i_{\text{MCP}}$, $p^i_{\text{PIP}}$ and $p^i_{\text{tip}}$ are the
positions of the MCP and PIP joints and of the fingertip of finger $i$; the follower's fingertip is a
\emph{reference point}, the origin of the model's fingertip body. $\delta_L$ and $\delta$ are the
distances between the thumb tip and another fingertip on the leader and on the follower, and $\Delta$ is the change between neighbouring frames. Flexion is expressed as the
fraction of the available range in use, $0$ open and $1$ fully flexed. The leader's MCP, PIP and DIP
bending angles of finger $i$, normalised by their range of motion, are $u^i_{\text{MCP}}$,
$u^i_{\text{PIP}}$ and $u^i_{\text{DIP}}$; on the follower, $\hat u^i_k$ is the angle of the $k$-th flexion joint
of finger $i$, counted from proximal to distal and normalised by its limits, where a flexion joint
is one that changes the finger's straightness (abduction joints are not; a coupled joint follows
its driver). The operator's ranges are estimated once per operator and held fixed thereafter, in
training and in the live experiments alike.

Geometric Retargeting (GeoRT)~\cite{yin2025geort} observes the 3-D fingertip position and trains $\IK$
with five objectives: \emph{direction preservation} $\Lc{dir}$, the cosine between a small leader
displacement and the resulting follower displacement; \emph{flatness} $\Lc{flat}$, the second
difference of $\hat x$ along that displacement; \emph{workspace coverage} $\Lc{cov}$, the Chamfer
distance between the embedded tips and the reachable cloud $W_i$; \emph{pinch} $\Lc{pinch}$, which
lowers $\delta$ whenever $\delta_L$ is below a threshold; and a \emph{self-collision} penalty
$\Lc{col}$, left unimplemented in its released code (Sec.~\ref{sec:col}). We keep the five as one
term,
\begin{equation}
\begin{aligned}
  \Lc{GeoRT} ={}& \Lc{dir} + \lambda_{\text{flat}}\Lc{flat}
             + \lambda_{\text{cov}}\Lc{cov} \\ &+ \lambda_{\text{pinch}}\Lc{pinch} + \lambda_{\text{col}}\Lc{col},
\end{aligned}
  \label{eq:geort}
\end{equation}
where each $\lambda$ is a scalar weight, a hyperparameter whose values Sec.~\ref{sec:total} lists,
and change only the pinch term (Sec.~\ref{sec:pinch}). Every term of \eqref{eq:geort} describes the
fingertip --- its direction, smoothness, spatial coverage and contacts --- and none describes the
posture that produces it (Fig.~\ref{fig:example}). The terms of Sec.~\ref{sec:method} supply that
posture; \eqref{eq:geort} keeps the fingertip motion.

\section{Method}
\label{sec:method}
One term carries the contribution: the posture that fingertip position leaves undetermined is
decided by normalised flexion semantics, corresponding joints of leader and follower using the same
fraction of their flexion ranges, pooled onto the joints the follower actuates
(Sec.~\ref{sec:semantic}). The rest of the method exists to let this term act. The observation
gains the proximal-phalanx direction so that the map can see the posture it is asked to produce,
and the FK surrogate is refitted to predict it (Sec.~\ref{sec:obs}); a collision surrogate makes
penetration differentiable (Sec.~\ref{sec:col}); the pinch target is replaced by one that both
hands can meet, so closing a pinch does not fight the posture (Sec.~\ref{sec:pinch}); and
Sec.~\ref{sec:total} assembles the objective and its weights.

\subsection{A 6-D keypoint and its FK surrogate}
\label{sec:obs}
We add to each fingertip the unit direction of the proximal phalanx,
$d^i=\unit(p^i_{\text{PIP}}-p^i_{\text{MCP}})$ (thumb: metacarpal):
\begin{equation}
  x^i = \big[\, p^i_{\text{tip}},\; d^i \,\big] \in \R^{6}.
\end{equation}
Any leader that exposes finger joints, glove or hand tracker, provides it, so both leaders produce
observations with identical semantics. The keypoint is both the input of $\IK_i$ and the output of
$\FK_i$: the FK surrogate, a per-finger MLP of the finger's joints, is fitted once per follower to
the fingertip and proximal-phalanx direction given by its kinematic model, over configurations
sampled within the joint limits without self-penetration (median errors: tip below $1$\,mm,
direction below $0.5^\circ$). The fingertip positions of the same samples form the reachable cloud
$W_i$ of the coverage objective. Following GeoRT we learn
$\FK_i$ rather than differentiate each kinematic model: one interface and one batched pass then
serve all eight hands. Since the MCP joint is fixed in the wrist frame, $d^i$ is equivalent to the
PIP position: the map is conditioned on which joint bends, not only on where the tip is, and
objectives on the finger interior can be evaluated on $\hat x$. A direction rather than a
position is compared, since leader and follower phalanges differ in length; it is only a weak
supervisor of abduction, which Sec.~\ref{sec:semantic} targets with a dedicated term.

\subsection{Collision surrogate}
\label{sec:col}
Penetration depth is not a differentiable function of the joints, so the self-collision penalty
uses a second surrogate, an MLP of all joints of the hand, since collisions occur between fingers:
$C(q)\ge0$ is the deepest penetration in millimetres, zero without contact, between two links of the
hand, fingertips included, other than the middle links of two different fingers. It is fitted once
per follower to the depths of its collision geometry over configurations within the joint limits
(hold-out error ${\le}1.5$\,mm) and frozen with the FK. Penetration beyond $5$\,mm is penalised,
$\Lc{col}=\E[\relu(C(\tilde q)-5\,\text{mm})]$, which leaves room for the pressing that the pinch
margin asks (Sec.~\ref{sec:pinch}).

\subsection{Joint-semantic objectives}
\label{sec:semantic}
The keypoint tells the map how the operator's finger is bent; an objective must still say how the
follower's should be.

\textbf{Correspondence.} Rather than matching joint angles directly, we align corresponding joints 
by their relative flexion within their available ranges (Sec.~\ref{sec:problem}). 
Two rules fix which leader slots each follower joint follows, both read
from the follower's kinematic model and the capture, so a new hand needs no hand-made table.
(i) A finger with $K$ flexion joints splits the leader's three-slot chain into $K$ equal
proximal-to-distal intervals, and its $k$-th joint follows $u^i_k$, the mean of the slots its
interval covers: one to one for $K{=}3$; $(u^i_{\text{MCP}}{+}u^i_{\text{PIP}})/2$ and
$(u^i_{\text{PIP}}{+}u^i_{\text{DIP}})/2$ for $K{=}2$; the mean of all three for $K{=}1$. The rule
is defined for any $K$, and $K$ is read per finger from the follower's kinematic model (the Tesollo
index has three flexion joints, its little finger two). (ii) The thumb pairs the leader's CMC, MCP and IP with the robot's opposition,
proximal and distal joints, the opposition pair for evaluation only (Sec.~\ref{sec:limits}), and
drops a leader axis that the capture barely moves (range below $35^\circ$). On \HandX, each finger
actuates its MCP and PIP, and the DIP follows the PIP. An operator frame that bends the index at
the PIP and DIP ($0.08$, $0.55$ and $0.74$ of the MCP, PIP and DIP ranges) asks the MCP for $0.31$
and the PIP for $0.65$, and the retargeted finger uses $0.25$ and $0.58$. Pooling
does not reproduce the operator's bend joint by joint --- a two-joint finger cannot hold its base
as straight as the operator holds the MCP --- but it carries the proximal-to-distal gradient
across, and since every target is a fraction of an actuated joint, none asks for an angle the
structure cannot take.

\textbf{Posture.} With the targets $u^i_k$ of rule (i), the follower should use the same fraction of
its range as the operator, with the same amplitude over time and at the same abduction:
\begin{equation}
  \begin{aligned}
  \Lc{pose} = {}& \lambda_{\text{flex}}\,\E\big[\lVert \hat u-u\rVert^2\big]
            + \lambda_{\text{span}}\,\E\big[(\operatorname{std}_t\hat u-\operatorname{std}_t u)^2\big]\\
            &+ \lambda_{\text{abd}}\,\E\big[\lVert \hat s-s\rVert^2\big].
  \end{aligned}
  \label{eq:pose}
\end{equation}
The first term is the alignment itself and settles what the fingertip terms leave open
(Sec.~\ref{sec:abl});
the second, with $\operatorname{std}_t$ the standard deviation over the frames of a batch,
cancels the shrinkage that a least-squares fit of a noisy target produces. The third
matches abduction through $s^i=d^i\!\cdot n^i$, the projection of the proximal direction onto the
normal of the finger's flexion plane, which flexion leaves unchanged; the thumb is excluded, since
its lateral axis means opposition on some hands and not on others.

\textbf{Continuity and regularisation.} A \emph{joint-velocity} bound in physical units,
$\Lc{jvel}=\E\big[\relu(\lVert\Delta q^{\text{th}}\rVert_{\deg}-\gamma\lVert\Delta p^{\text{th}}_L\rVert_{\text{mm}})^2\big]$
with $\gamma=1\ \deg/\text{mm}$, keeps neighbouring frames close together in joint space; it is
applied to the thumb $\text{th}$, whose wide joint ranges and role in every pinch make it where a
small fingertip error becomes the largest joint step. A
\emph{straightness} term matches how far the whole finger is curled, through
$c^i=\unit(p^i_{\text{PIP}}-p^i_{\text{MCP}})\cdot\unit(p^i_{\text{tip}}-p^i_{\text{MCP}})$, which
is $1$ on a straight finger and falls as it closes: $\Lc{str}=\E[(c-\hat c)^2]$, read from the 6-D
keypoint on both sides. It catches what the range ratio cannot see on its own, a follower that
curls while the leader is open. Two small terms complete the objective: $\Lc{prox}=-\E[\,\hat d\cdot d\,]$ aligns
the follower's proximal phalanx with the leader's, and a joint-limit barrier
$\Lc{lim}=\E[\relu(\lvert\tilde q_n\rvert-(1-\epsilon))^2]$ on joints normalised to $[-1,1]$, with
$\epsilon=0.1$, keeps the output off its limits:
\begin{equation}
  \Lc{reg} = \lambda_{\text{str}}\Lc{str} + \lambda_{\text{jvel}}\Lc{jvel}
           + \lambda_{\text{prox}}\Lc{prox} + \lambda_{\text{lim}}\Lc{lim}.
  \label{eq:reg}
\end{equation}
Stating the velocity bound in degrees rather than normalised units lets one setting serve hands
whose joint ranges differ several-fold.

\subsection{Pinch capture radius}
\label{sec:pinch}
The pinch term acts on thumb--finger pairs and is gated by the leader: a pair enters with weight
$g=\exp(-\delta_L^2/\tau^2)$, $\tau=12.5$\,mm ($20$\,mm for the Allegro with the tracker). It
penalises $\delta$ as predicted by the FK surrogate, a distance between reference points and not
between the finger surfaces. GeoRT's penalty is $e(\delta)=\delta^2$, and its target is met on
neither side: on the robot, two reference points are still $1$--$3.5$\,mm apart when the surfaces
meet (medians over our eight hands), and on the leader, glove and tracker report the fingertips
about $8$\,mm apart at a real pinch ($7.7$ and $8.0$\,mm medians; $13$\,mm at the 90th percentile).
The quadratic never saturates, and the frames that cannot close dominate the term. We bound the
pull with a \emph{capture radius} $\rho$,
\begin{equation}
  e(\delta) = \bar\rho^{\,2}\Big(1-\exp\big(-\relu(\delta-m)^2/\bar\rho^{\,2}\big)\Big),\qquad \bar\rho=\rho-m,
\end{equation}
the Welsch robust loss: a local attractor that finishes closing fingers that are already close and
whose influence vanishes beyond $\rho$. The fingertip thickness enters only through the margin $m$:
since the reference points stand $1$--$3.5$\,mm apart at surface contact, $m=2$\,mm stops the pull
near contact, while $m\le0$ asks the reference points to meet, that is, to press the pads together
by that offset. The common recipe uses $m=2$\,mm, and the per-hand recipes choose among $2$, $0$ and
$-3$\,mm (Sec.~\ref{sec:total}). The leader, not the hand, bounds $\rho$ from below: radii shorter
than the separation the device reports leave the pinch open, so we select $\rho$ per hand between
$15$ and $25$\,mm, above its 90th percentile, where the result is flat (Sec.~\ref{sec:abl}). The
contact metrics of Sec.~\ref{sec:metrics} are measured on surfaces instead. The pinch term
averages $e(\delta)$ with the gate, $\Lc{pinch}^{\rho}=\sum_{\text{pairs}}\E[g\,e(\delta)]/\E[g]$, and
$\Lc{GeoRT}$ with it is written $\Lc{GeoRT}^{\rho}$.

\subsection{Training objective}
\label{sec:total}
\begin{equation}
  \Lc{} = \Lc{GeoRT}^{\rho} + \Lc{pose} + \Lc{reg}.
  \label{eq:total}
\end{equation}
Weights are relative to the unweighted direction term, as in GeoRT. The common recipe, which
Table~\ref{tab:abl} uses as its reference, sets
$(\lambda_{\text{flat}},\lambda_{\text{cov}},\lambda_{\text{col}})=(0.5,20,0.5)$,
$(\lambda_{\text{flex}},\lambda_{\text{span}},\lambda_{\text{abd}})=(2.5,12.5,0)$ and
$(\lambda_{\text{str}},\lambda_{\text{jvel}},\lambda_{\text{prox}},\lambda_{\text{lim}})=(2,2.5,2,0.5)$,
with $\lambda_{\text{pinch}}$ and $\rho$ per hand ($\lambda_{\text{jvel}}{=}5$ on \HandX). For the
main results $\lambda_{\text{pinch}}\in[0.5,3]{\times}10^3$, $\rho\in[15,25]$\,mm,
$m\in\{2,0,-3\}$\,mm, $\lambda_{\text{col}}\in[0.5,2]$, $\lambda_{\text{flex}}\in[2.5,7.5]$,
$\lambda_{\text{abd}}\in\{0,2,4\}$, the share of pinch frames in each batch and the training length
are re-selected per hand and leader; $\lambda_{\text{flat}}$, $\lambda_{\text{span}}$ and
$\lambda_{\text{str}}$ stay shared, and $\lambda_{\text{cov}}$, $\lambda_{\text{jvel}}$ change on
three of the sixteen hand--leader pairs. Tuning of this size is the price of the formulation, not a
saving over the optimisation-based baselines, which we sweep on the same budget
(Sec.~\ref{sec:exp-setup}); the shared common recipe alone reaches $0.82$ (Table~\ref{tab:abl})
against $0.55$ for the best GeoRT configuration.

\textbf{Training.} $\IK_i$, $\FK_i$ and $C$ are the same three-layer MLP with $128$ hidden units.
$\FK_i$ and $C$ are fitted once per follower on $10^5$ and $6{\times}10^4$ sampled configurations
and frozen; $\IK$ is then trained with AdamW at $10^{-4}$ for $200$ epochs on batches of $2048$
leader frames, a fixed share of them pinch frames. No step uses a label.

\begin{figure*}[!t]
  \centering
  \begin{minipage}[c]{0.66\textwidth}
    \begin{subfigure}{0.49\linewidth}
      \centering
      \includegraphics[width=\linewidth]{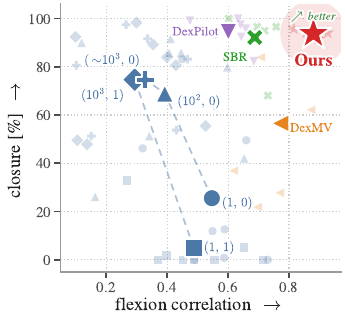}
      \caption{Posture vs.\ closing.}
      \label{fig:tradeoff-a}
    \end{subfigure}\hfill
    \begin{subfigure}{0.49\linewidth}
      \centering
      \includegraphics[width=\linewidth]{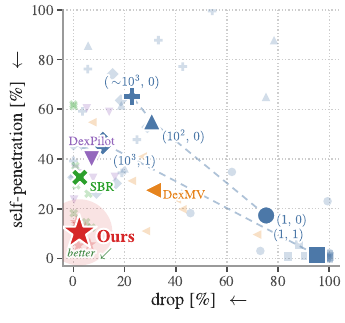}
      \caption{Holding vs.\ penetration.}
      \label{fig:tradeoff-b}
    \end{subfigure}
  \end{minipage}\hfill
  \begin{minipage}[c]{0.31\textwidth}
    \caption{Trade-offs with the MANUS glove. Large markers: eight-hand means; small markers:
  individual hands; arrows point to the better side. GeoRT (blue) is labelled by its pinch
  weight and collision penalty $(\lambda_{\text{pinch}}, \lambda_{\text{col}})$ ($0$: ${\le}10^{-3}$; ${\sim}10^3$: per hand). Only
  ours reaches the better corner in both planes.}
    \label{fig:tradeoff}
  \end{minipage}
\end{figure*}
\section{Experiments}
\label{sec:exp}

\subsection{Setup}
\label{sec:exp-setup}
\textbf{Hands.} Eight followers in two groups: four serial linkages with every joint actuated ---
Tesollo DG-5F ($20$ joints), Wonik Allegro ($16$), Robotis SH5 ($20$), WuJi ($20$) --- and four
that couple the two distal flexion joints of each finger at a fixed ratio (on \HandX{} and the
MANO model also the thumb's IP to its MCP), so fewer joints are actuated than move: \HandX{} ($15$
of $20$), Shadow ($18$ of $22$), a MANO-based model ($15$ of $20$) and mimic~P0.50 ($16$ of $20$),
the hand the baselines' released constants were tuned on. The map outputs the actuated joints and
the coupled ones follow, in the FK surrogate as in MuJoCo~\cite{todorov2012mujoco}. Every mean is
over the eight hands.

\textbf{Leaders.} (i) The MANUS Metaglove recordings released with SBR~\cite{malate2026smooth}
(two operators, $10\,000$ frames at $118$\,Hz), rotated into our wrist convention; (ii) Meta~Quest~3
hand tracking (one operator, $11\,131$ frames at $60$\,Hz). Both produce the same 6-D observation.
All per-hand constants, ours and the baselines', were first set on a separate glove capture that no
reported number uses; the learned maps are trained, without labels, on the capture they are
evaluated on, with the constants of Sec.~\ref{sec:total} re-selected per hand (a second operator:
Sec.~\ref{sec:limits}).

\textbf{Baselines.} We compare against the four retargeters of Table~\ref{tab:methods}
(Sec.~\ref{sec:related}): DexPilot~\cite{handa2020dexpilot},
DexMV~\cite{qin2022dexmv} (the chain-matching retargeter of its released code),
GeoRT~\cite{yin2025geort} (re-implemented on our FK surrogate and workspace cloud, so that only
the objectives differ from ours) and SBR~\cite{malate2026smooth}, all on the same robot models and
captures as ours. Constants their original settings fix for a single hand are swept per hand, and
each baseline is reported at the configuration best on posture and contact together; the GeoRT
weighting is re-selected per capture, DexPilot and SBR keep the tuning-capture configuration,
since their constants describe the hand rather than the leader, and DexMV has none to choose.

\subsection{Metrics}
\label{sec:metrics}
Each metric is computed from one run per method and hand, replayed on the same capture;
robot fingertips and contacts come from MuJoCo kinematics of the retargeted, limit-clipped joints,
not from the neural FK. A \emph{human pinch} is a frame in which the operator's thumb tip is within
$15$\,mm of another fingertip, and a \emph{sustained pinch} is a run of at least $20$ such
thumb--index frames. The main metric is posture correspondence; the others check that fingertip
motion is kept.
\begin{itemize}[leftmargin=*,nosep,topsep=1pt]
\item \textbf{corr} (posture): whether each robot joint flexes in step with the operator's
  corresponding joint. The target $u^i_k$ of rule (i) and the follower's $\hat u^i_k$
  (Sec.~\ref{sec:problem}), the latter from the replayed joints, are correlated slot by slot,
  \begin{equation}
    \mathrm{corr}=\frac{1}{|\mathcal{S}|}\sum_{(i,k)\in\mathcal{S}}\operatorname{Pearson}_t\big(u^i_k,\,\hat u^i_k\big),
    \label{eq:corr}
  \end{equation}
  where $\operatorname{Pearson}_t$ is the Pearson correlation~\cite{pearson1896regression} over frames and $\mathcal{S}$ the
  slots paired by the correspondence. Unlike kv, corr scores which joints move the fingertips
  rather than where the tips go. Pearson is invariant to offset and gain: corr asks whether each
  joint flexes in step with the operator's, not whether the fractions coincide, so it neither
  rewards matching $\Lc{pose}$'s target nor sees a compressed amplitude; the fractions themselves
  are read off in Fig.~\ref{fig:example} and Sec.~\ref{sec:semantic}.
\item \textbf{kv} (fingertip motion): the keyvector cosine of \cite{malate2026smooth}, the median over
  frames of the cosine similarity between corresponding human and robot vectors joining fingertip
  pairs.
\item \textbf{closure} [\%] (pinch closure rate): fraction of human-pinch frames in which the two
  fingertips' collision geometries touch, over every thumb--finger pair.
\item \textbf{drop} [\%] (pinch drop rate): fraction of frames inside sustained pinches in which the
  thumb--index contact is lost.
\item \textbf{jump} [\%] (continuity): fraction of frames in which a thumb joint moves by more than
  $10^\circ$.
\item \textbf{pen} [\%] (self-collision): the self-collision rate~\cite{sivakumar2022telekinesis,malate2026smooth},
  frames in which the penetration of Sec.~\ref{sec:col}, measured on the collision geometry,
  exceeds $5$\,mm.
\end{itemize}
Three of these are close to what we optimise. \textbf{corr} uses the same slot correspondence as
the range-ratio term of \eqref{eq:pose}, so we also report it under a correspondence we do not
train on, the one-to-one pairing of the leader's MCP, PIP and DIP with the follower's
proximal-to-distal flexion joints (Sec.~\ref{sec:h2r}); \textbf{pen} uses the tolerance of
$\Lc{col}$ and is read together with closure and drop, against which it trades; and \textbf{jump}
counts the thumb steps $\Lc{jvel}$ bounds, so we report it only across our own ablations. The rest
are taken from prior work.

\subsection{Human-to-robot retargeting}
\label{sec:h2r}
\begin{table}[!t]
  \centering\footnotesize\setlength{\tabcolsep}{2.4pt}\renewcommand{\arraystretch}{0.95}
  \caption{Posture correspondence (corr) with the MANUS glove and Meta Quest tracking, per hand,
  grouped into serial linkages and hands with coupled joints, and as the mean over the eight hands.
  Baselines at their per-hand best configuration (Sec.~\ref{sec:exp-setup}); best per column and leader
  in bold.}
  \label{tab:manus}
  \fitwidth{\begin{tabular}{@{}llccccccccc@{}}
\toprule
 & & \multicolumn{4}{c}{Serial linkage} & \multicolumn{4}{c}{Coupled joints} & \\
\cmidrule(lr){3-6}\cmidrule(lr){7-10}
 & & Tesollo & Allegro & SH5 & WuJi & \HandX & Shadow & MANO & mimic & Mean \\
\midrule
\multirow{5}{*}{\rotatebox{90}{Glove}} & DexPilot & 0.51 & 0.63 & 0.47 & 0.56 & 0.64 & 0.66 & 0.68 & 0.64 & 0.60 \\
 & DexMV & 0.81 & 0.83 & 0.86 & 0.87 & 0.71 & 0.62 & 0.70 & 0.77 & 0.77 \\
 & GeoRT & 0.40 & 0.47 & 0.20 & 0.48 & 0.45 & 0.62 & 0.64 & 0.54 & 0.47 \\
 & SBR & 0.60 & 0.69 & 0.61 & 0.70 & 0.76 & 0.72 & 0.73 & 0.70 & 0.69 \\
 & \textbf{Ours} & \textbf{0.88} & \textbf{0.86} & \textbf{0.90} & \textbf{0.93} & \textbf{0.89} & \textbf{0.88} & \textbf{0.82} & \textbf{0.90} & \textbf{0.88} \\
\midrule
\multirow{5}{*}{\rotatebox{90}{Tracker}} & DexPilot & 0.66 & 0.68 & 0.57 & 0.70 & 0.76 & 0.78 & 0.78 & 0.61 & 0.69 \\
 & DexMV & 0.91 & \textbf{0.89} & \textbf{0.91} & 0.83 & 0.86 & 0.75 & 0.86 & 0.80 & 0.85 \\
 & GeoRT & 0.53 & 0.70 & 0.12 & 0.52 & 0.61 & 0.77 & 0.84 & 0.57 & 0.58 \\
 & SBR & 0.69 & 0.79 & 0.74 & 0.75 & 0.84 & 0.83 & 0.80 & 0.64 & 0.76 \\
 & \textbf{Ours} & \textbf{0.94} & 0.86 & 0.89 & \textbf{0.87} & \textbf{0.94} & \textbf{0.91} & \textbf{0.91} & \textbf{0.92} & \textbf{0.91} \\
\bottomrule
\end{tabular}
}
\end{table}
\begin{table}[!t]
  \centering\footnotesize\setlength{\tabcolsep}{3pt}\renewcommand{\arraystretch}{0.95}
  \caption{What the posture gain leaves intact: fingertip motion, contact and self-penetration,
  means over the eight hands. Per-hand values are in the supplementary material.}
  \label{tab:retained}
  \fitwidth{\begin{tabular}{@{}lcccccccc@{}}
\toprule
& \multicolumn{4}{c}{Glove} & \multicolumn{4}{c}{Tracker} \\
\cmidrule(lr){2-5}\cmidrule(lr){6-9}
Method & kv$\uparrow$ & closure$\uparrow$ & drop$\downarrow$ & pen$\downarrow$ & kv$\uparrow$ & closure$\uparrow$ & drop$\downarrow$ & pen$\downarrow$ \\
\midrule
DexPilot & \textbf{0.995} & \textbf{94.4} & 7.12 & 39.9 & \textbf{0.994} & 76.2 & 8.00 & 32.0 \\
DexMV & 0.990 & 56.6 & 31.09 & 27.4 & 0.993 & 46.4 & 51.20 & 19.4 \\
GeoRT & 0.955 & 87.0 & 5.05 & 41.4 & 0.962 & 81.4 & 8.61 & 42.3 \\
SBR & 0.994 & 92.2 & 2.52 & 32.6 & 0.991 & 88.1 & 5.42 & 26.2 \\
\textbf{Ours} & 0.973 & 93.8 & \textbf{2.30} & \textbf{10.5} & 0.987 & \textbf{89.8} & \textbf{3.31} & \textbf{14.4} \\
\bottomrule
\end{tabular}
}
\end{table}
\begin{figure*}[!t]
  \centering
  \begin{subfigure}[t]{0.5223\textwidth}   
    \centering
    \includegraphics[width=\linewidth]{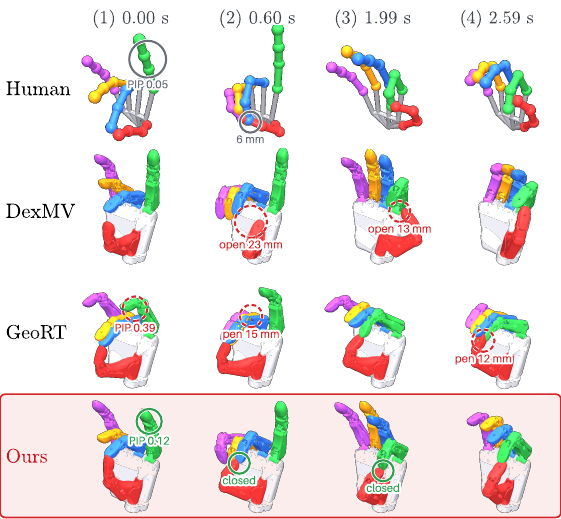}
    \caption{\HandX{} (coupled joints), tracker.}
    \label{fig:example-a}
  \end{subfigure}\hfill
  \begin{subfigure}[t]{0.4581\textwidth}
    \centering
    \includegraphics[width=\linewidth]{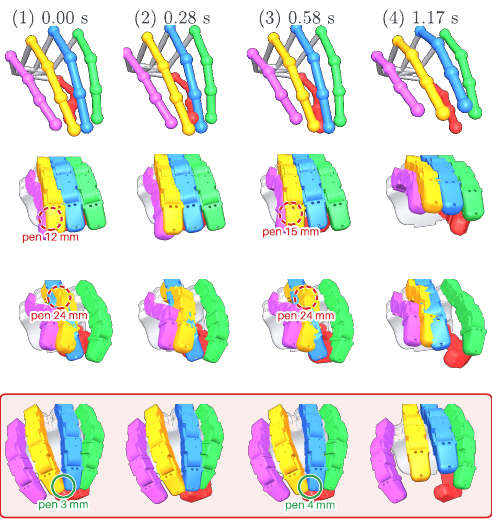}
    \caption{Robotis SH5 (serial linkage), tracker, seen from the palm.}
    \label{fig:example-b}
  \end{subfigure}
  \caption{Two replayed segments at four instants, a coupled hand (a) and a serial hand (b),
  with the two baselines that stand for the two sides of Sec.~\ref{sec:intro}. Circles mark where to
  look (dashed red: a method departs from the human; green: ours); labels give the fraction of
  the PIP range in use, the surface gap or the penetration depth that pen counts (Sec.~\ref{sec:metrics}). At
  (2) on \HandX, GeoRT and ours both place the middle fingertip on
  the thumb, but only ours reproduces the human hand shape. DexPilot and SBR are in the
  supplementary video.}
  \label{fig:example}
\end{figure*}
Three questions organise the comparison: whether the operator's posture is recovered
(Table~\ref{tab:manus}), what recovering it costs in fingertip motion, contact and
self-penetration (Table~\ref{tab:retained}, Fig.~\ref{fig:tradeoff}), and which component carries
each effect (Sec.~\ref{sec:abl}); Sec.~\ref{sec:real} then asks whether the difference carries to
a robot.

\textbf{Posture correspondence.} Ours reaches a flexion correlation of $0.88$ with the glove and
$0.91$ with the tracker, the highest on every hand with the glove and on six of the eight with the
tracker, where DexMV leads on the Allegro and the SH5 (Table~\ref{tab:manus}). With one-to-one
slots in place of rule (i), ours stays highest on seven hands with the glove and five with the
tracker ($0.87$ and $0.90$ against $0.81$ and $0.87$ for DexMV). The fingertip-only map is the
lowest: GeoRT reaches $0.47$ and $0.58$ on average, and $0.20$ and $0.12$ on the Robotis SH5, whose
three actuated flexion joints per finger leave the interior least constrained. No weighting
recovers the posture: its pinch weight trades closing against flexion
(Fig.~\ref{fig:tradeoff}(a)), from closure $26\,\%$ at a correlation of $0.55$, its highest, at the
released $\lambda_{\text{pinch}}{=}1$, to closure $75\,\%$ at $0.29$ at the $10^{3}$ of
\cite{yin2025geort}, where the all-pair pinch term, the only objective reaching beyond the tip,
dominates. DexPilot ($0.60$) and SBR ($0.69$) sit between GeoRT and DexMV: neither reads the
operator's joints, but each carries a per-frame bias --- the previous-frame warm start, the
neutral-pose prior --- that settles the interior consistently without making it follow the
operator.

\textbf{Serial and coupled hands.} The two ways in which the baselines obtain a posture fail on
opposite groups of Table~\ref{tab:manus}. The fingertip-based methods lose most on the serial hands,
where three actuated flexion joints leave the interior least constrained: GeoRT's correlation is $0.39$ there and
$0.56$ on the coupled hands, and DexPilot and SBR also score $0.08$--$0.11$ lower on the serial ones.
Joint transfer loses most on the coupled hands, whose joints cannot take the operator's
independently: DexMV's correlation falls from $0.84$ to $0.70$ and its closure from $71$ to $43\,\%$
($0.89$ to $0.82$ and $63$ to $30\,\%$ with the tracker). Ours is $0.89$ on the serial and $0.87$ on the
coupled hands ($0.89$ and $0.92$ with the tracker), with $94\,\%$ closure on both groups of the
glove capture. \HandX{} makes the
mismatch concrete: its thumb IP follows the MCP, leaving one flexion joint for the operator's MCP and
IP. DexMV starts that joint at the MCP angle, which barely moves in the glove capture, and its
position targets do not pull it away, so its thumb flexion follows the operator's at a correlation
of $-0.04$ (ours $0.76$) and its \HandX{} correlation is
$0.71$ against $0.89$ for ours. Its solver still closes $84\,\%$ of the glove pinches, but only
$18\,\%$ of the tracker pinches (ours $94$ and $88\,\%$). The groups also differ in make and size,
so we read these as consistent trends, not a controlled comparison.

\begin{table}[!t]
  \centering\footnotesize\setlength{\tabcolsep}{4pt}\renewcommand{\arraystretch}{1.0}
  \caption{Ablations with the MANUS glove, means over the eight hands. Each row changes one item of
  the common recipe (Sec.~\ref{sec:total}) and keeps everything else fixed.}
  \label{tab:abl}
  \fitwidth{\begin{tabular}{lccccc}
\toprule
Variant & corr$\uparrow$ & closure$\uparrow$ & drop$\downarrow$ & jump$\downarrow$ & pen$\downarrow$ \\
\midrule
3-D fingertip observation & 0.800 & 84.5 & 7.25 & 0.27 & 8.5 \\
w/o range-ratio $\Lc{flex}$ & 0.613 & 90.3 & 6.27 & 0.27 & 8.3 \\
w/o joint-velocity $\Lc{jvel}$ & 0.824 & 86.4 & 5.34 & 1.27 & 8.9 \\
w/o capture radius & 0.811 & 85.5 & 6.93 & 0.40 & 7.9 \\
w/o collision surrogate & 0.824 & 88.3 & 3.86 & 0.35 & 24.7 \\
w/o penetration depth (label only) & 0.814 & 82.8 & 10.46 & 0.38 & 6.4 \\
\midrule
Common recipe & 0.823 & 87.0 & 6.65 & 0.32 & 7.8 \\
\bottomrule
\end{tabular}}
\end{table}
\textbf{A noisier leader.} With Quest tracking the fingertip-only map loses more of the posture
(Table~\ref{tab:manus}), a noisier fingertip signal settling more readily on whatever
configuration satisfies the tips, while SBR, tuned on the glove, loses contact instead (drop $2.5$
to $5.4\,\%$); ours keeps $0.91$ at a drop rate of $3.3\,\%$.

\textbf{Examples.} Fig.~\ref{fig:example} shows the same comparison over time. On \HandX{} DexMV
leaves both pinches open, GeoRT closes them but bends the index the operator holds straight
($0.39$ against $0.05$), and ours closes both with the operator's posture; on the Robotis SH5
GeoRT and DexMV press fingers into each other ($8$--$25$\,mm of penetration) where ours stays at
$0$--$6$\,mm. The segments were chosen to show these differences; the tables give how often they
occur.

\textbf{What is retained.} All methods follow the fingertip motion closely (kv $\ge0.95$,
Table~\ref{tab:retained}); ours, at $0.97$ and $0.99$, stays above GeoRT. The pinch is kept: ours closes $94\,\%$ of the glove pinches and loses
$2.3\,\%$ of the sustained ones, on a par with the best per-frame method on either count, and
stays below $7\,\%$ drop on every hand. The baselines pay for contact in ways ours does not
(Fig.~\ref{fig:tradeoff}(b)). DexPilot has no collision term and reaches the contact through the
hand ($40\,\%$ of frames with more than $5$\,mm of self-penetration, against $10\,\%$ for ours).
GeoRT's penetration rises with its pinch weight ($17$, $55$, $65\,\%$ at $\lambda_{\text{pinch}}{=}1$, $10^2$,
${\sim}10^3$), since the unreachable target of Sec.~\ref{sec:pinch} keeps pulling after contact, and a
collision term moves it along this trade-off rather than off it. SBR holds the pinch only with
per-hand weights, at three times our penetration. DexMV stays near the operator's joints but has no contact
term and leaves many pinches open (closure $57\,\%$). Each baseline thus reaches the better
corner of one plane of Fig.~\ref{fig:tradeoff}; ours is alone in both. Continuity is kept as well: the joint-velocity bound holds neighbouring frames
together, and removing it multiplies the thumb's inter-frame steps fourfold
(Sec.~\ref{sec:abl}).

\begin{figure}[!t]
  \centering
  \begin{subfigure}{0.325\linewidth}\centering
    \includegraphics[width=\linewidth]{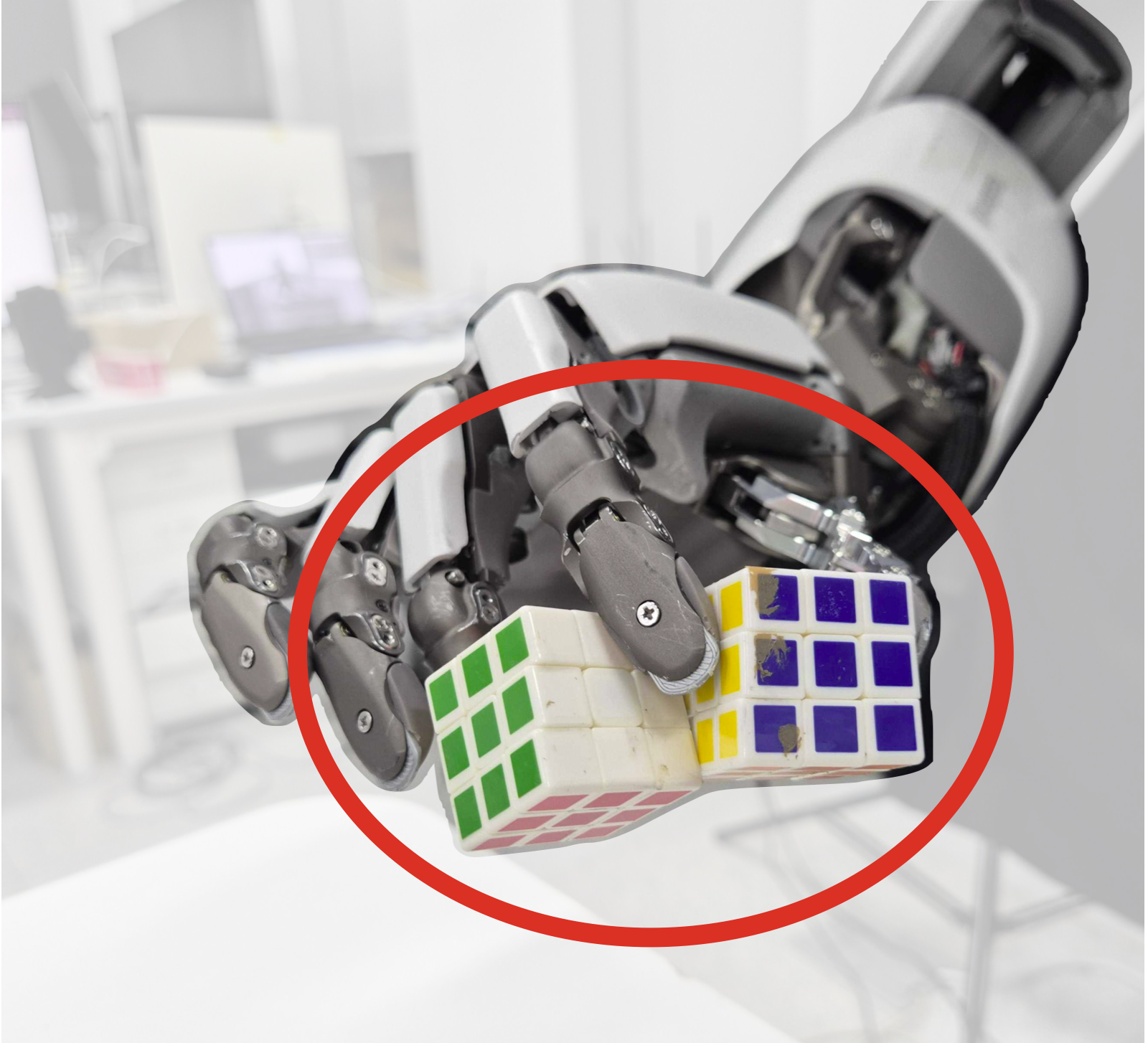}
    \caption{Two-cube grasp.}\label{fig:real-cubes}
  \end{subfigure}\hfill
  \begin{subfigure}{0.325\linewidth}\centering
    \includegraphics[width=\linewidth]{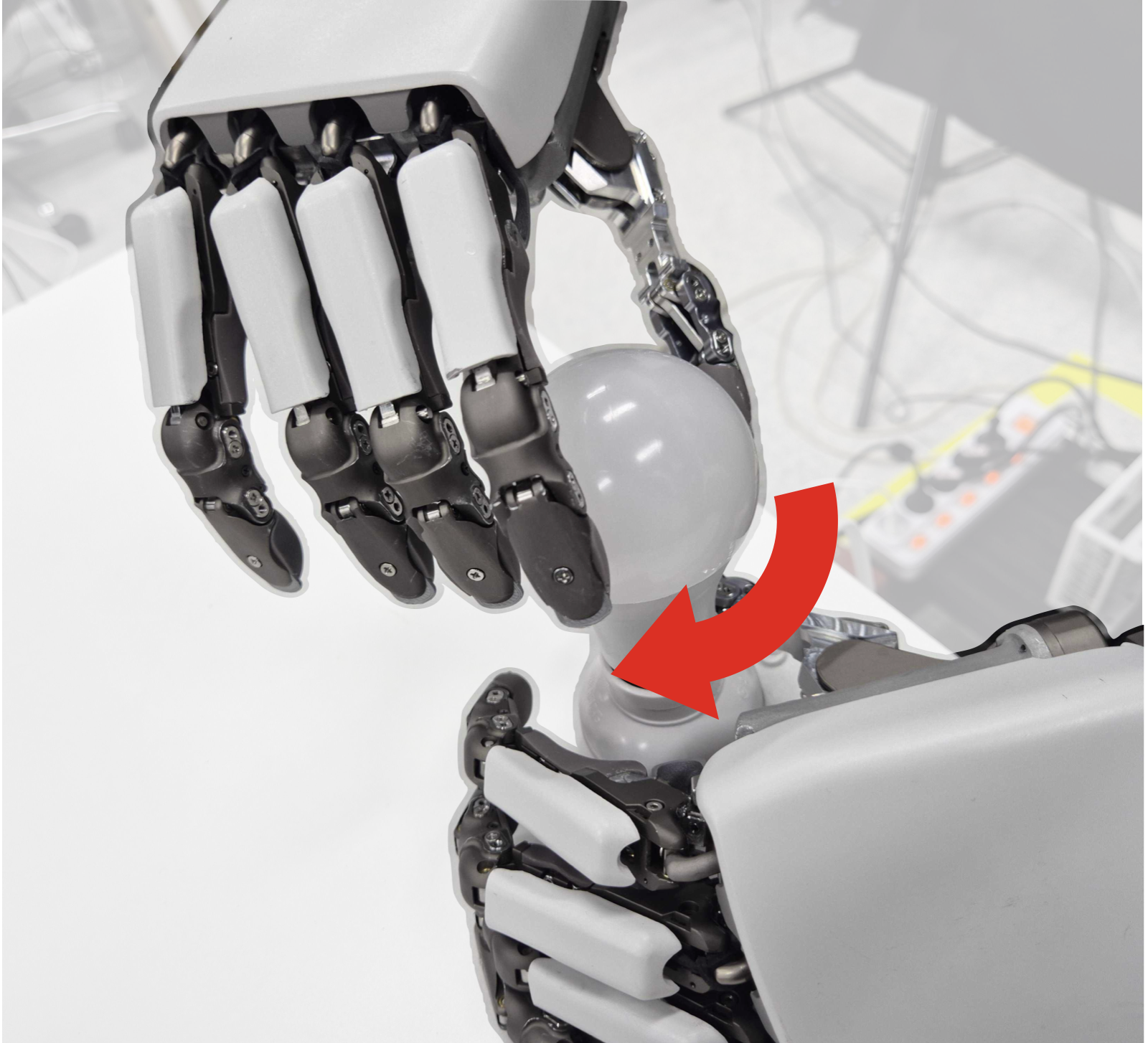}
    \caption{Bulb rotation.}\label{fig:real-bulb}
  \end{subfigure}\hfill
  \begin{subfigure}{0.325\linewidth}\centering
    \includegraphics[width=\linewidth]{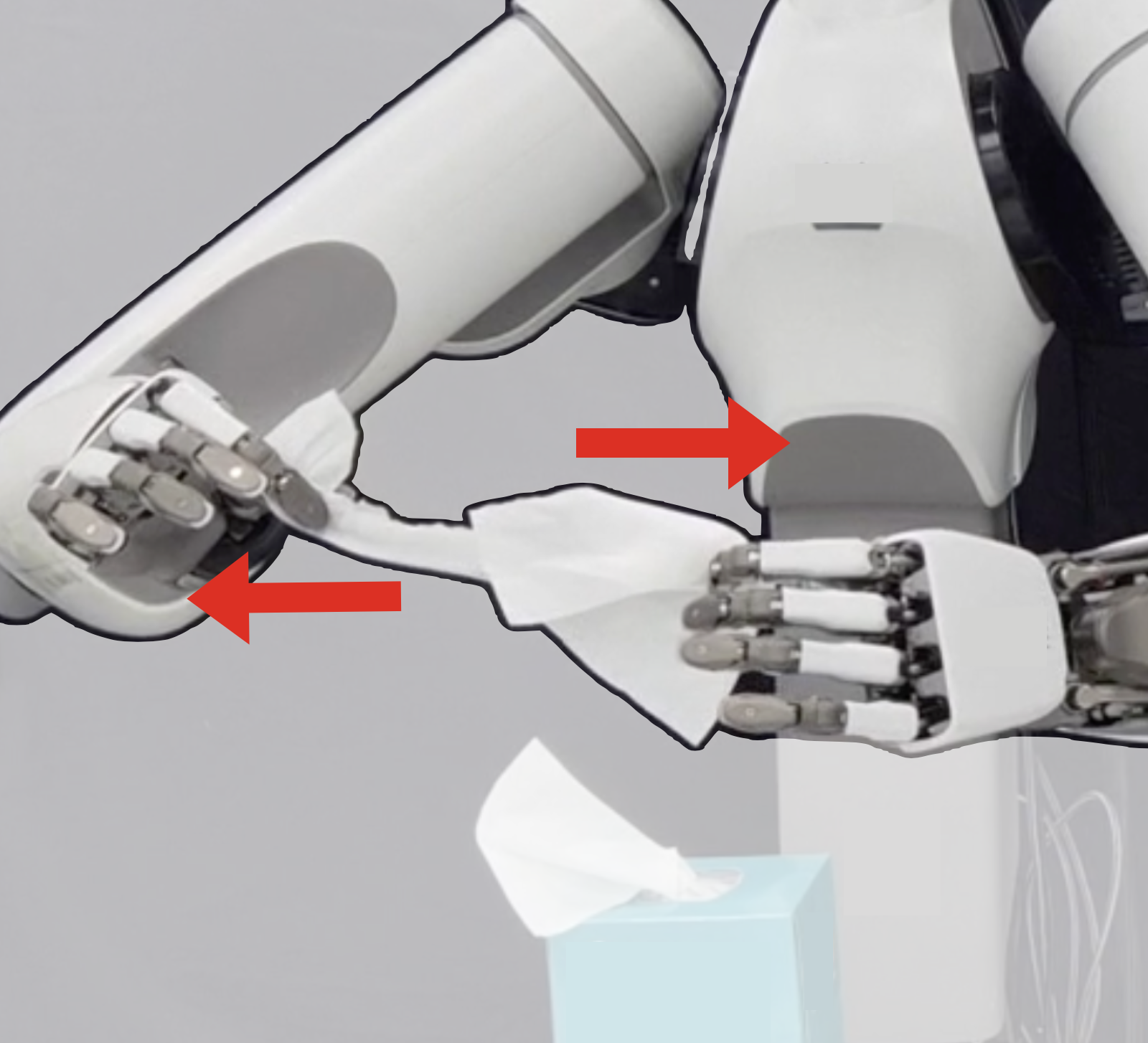}
    \caption{Paper tearing.}\label{fig:real-tear}
  \end{subfigure}
  \caption{Real-robot teleoperation with \HandX{} on each arm of a bimanual humanoid: grasping two cubes with one hand (a),
  holding the socket with one hand while turning the bulb with the other (b), and pinching a sheet
  of paper with both hands to tear it (c).}
  \label{fig:real}
\end{figure}
\begin{table}[!t]
  \centering\footnotesize\setlength{\tabcolsep}{3.5pt}
  \caption{Real-robot teleoperation with \HandX{} on each arm, same operator: successful trials out of
  five and mean time of the successful trials [s]; best per column in bold.}
  \label{tab:real}
  \fitwidth{\begin{tabular}{lcccccc}
    \toprule
    & \multicolumn{2}{c}{Two-cube grasp} & \multicolumn{2}{c}{Bulb rotation} & \multicolumn{2}{c}{Paper tearing} \\
    \cmidrule(lr){2-3}\cmidrule(lr){4-5}\cmidrule(lr){6-7}
    Method & succ.$\uparrow$ & time$\downarrow$ & succ.$\uparrow$ & time$\downarrow$ & succ.$\uparrow$ & time$\downarrow$ \\
    \midrule
    DexMV & \textbf{4/5} & 41.0 & \textbf{5/5} & 44.2 & 0/5$^\dagger$ & -- \\
    GeoRT & \textbf{4/5} & 33.3 & \textbf{5/5} & 50.0 & \textbf{5/5} & 22.0 \\
    SBR   & 3/5 & \textbf{26.0} & \textbf{5/5} & 33.0 & \textbf{5/5} & \textbf{18.8} \\
    \textbf{Ours} & \textbf{4/5} & 26.3 & \textbf{5/5} & \textbf{20.0} & \textbf{5/5} & 19.0 \\
    \bottomrule
    \multicolumn{7}{@{}l}{\scriptsize $^\dagger$DexMV drew the sheet but did not tear it in any trial.}
  \end{tabular}}
\end{table}
\subsection{Ablations}
\label{sec:abl}

Each row of Table~\ref{tab:abl} retrains the common recipe with one item changed, with the FK
surrogate, capture, alignment and schedule fixed, and is evaluated with the metrics of Sec.~\ref{sec:metrics}.

\textbf{Each component owns one failure.} The range-ratio term owns the posture: removing it
raises closure from $87.0$ to $90.3\,\%$ but lowers the correlation by $26\,\%$ ($0.823$ to $0.613$),
so it is the term that settles the posture the fingertip objectives leave open. The collision surrogate owns
penetration: without it the fraction of frames with more than $5$\,mm of self-penetration rises from
$8$ to $25\,\%$, while the posture is unchanged and the pinch holds slightly better (drop $6.7$ to
$3.9\,\%$), since nothing resists pressing the fingers together; a label-trained classifier of the
same tolerance instead costs contact (closure to $82.8\,\%$, drop to $10.5\,\%$), its penalty
resisting the contact a pinch needs where the depth penalty is exactly zero. The joint-velocity
bound owns continuity: without it the thumb exceeds $10^\circ$ per frame in $1.27\,\%$ of frames
against $0.32\,\%$. The 3-D observation costs only $0.02$ of correlation under the common recipe,
since the flexion terms already read the interior through the 6-D FK, and $0.04$ with the per-hand
recipes of Table~\ref{tab:manus} ($0.88$ to $0.84$, drop $2.3$ to $4.0\,\%$).

\textbf{Capture radius.} Sweeping $\rho$ over five values per hand ($5$--$42$\,mm) shows a floor
set by the leader and a plateau above it: radii below the separation the glove reports leave the
pinch open (closure $3\,\%$ at $\rho=5$\,mm on mimic~P0.50), and between $13$ and $25$\,mm closure
and drop are flat across the eight hands. Its decisive effect is robustness: three FK surrogates
trained with different seeds are indistinguishable by tip error ($0.90$--$1.03$\,mm) yet give drop
rates of $4.2$, $1.7$ and $15.0\,\%$ without the radius and $3.5$, $3.3$, $3.5\,\%$ with it.

\subsection{Real-robot teleoperation}
\label{sec:real}
The retargeters run live on a bimanual humanoid with \HandX{} on each arm, driven by the
Meta~Quest~3 tracking of Sec.~\ref{sec:exp-setup} in one $30$\,Hz control loop, the joint command
passing through a first-order $5$\,Hz low-pass and nothing else. We compare against DexMV, GeoRT
and SBR; each task needs a posture and a contact at once (Fig.~\ref{fig:real}). \emph{Two-cube grasp}: one hand picks up a cube and keeps it while the
other fingers pick up a second, succeeding when both are held in the air for $3$\,s. \emph{Bulb
rotation}: one hand holds the socket in a wrap carried by the finger interior while the other
turns the bulb between thumb and fingertips, succeeding when the bulb lights up. \emph{Paper
tearing}: each hand pinches a thin sheet and the arms pull apart, succeeding when the paper tears
with both pinches holding. No trial is time-limited (Table~\ref{tab:real}).
\textbf{Results.} Success separates the methods on one task: DexMV drew the sheet in every trial
without tearing it, the pinch opening as the arms pulled --- the $18\,\%$ tracker closure of
Sec.~\ref{sec:h2r} on this hand ($88\,\%$ for ours) turning into an outcome. Time separates them
on the two tasks that load the finger interior: ours screws the bulb in $20.0$\,s where GeoRT,
placing fingertips on the bulb without the operator's wrap, takes $50.0$\,s, and leads the
two-cube grasp with SBR. Paper tearing is a fingertip pinch and nothing else, and the three
methods that hold it are within $3$\,s. Five trials by one operator are too few to measure a
difference; we report them as agreeing with Table~\ref{tab:manus} on where the differences
fall.

\section{Limitations and Conclusion}
\label{sec:limits}
Three limitations follow from the design. First, the posture objective supervises the flexion
chain and leaves the thumb's opposition to the tip-level terms, so the thumb--index aperture
tracks the operator less faithfully than the flexion does. Second, a learned map is tied to its
operator: on a second operator's capture ours and GeoRT both lose the pinch, where the per-frame
solvers are unaffected; a new operator costs a few minutes of retraining. Third, the pinch weight
and capture radius are still set per hand, and hands whose thumb cannot oppose most fingers are
outside the scope of pinch-based objectives.

This paper argued that neither fingertip agreement nor transferred joint angles determine how a
robot finger should bend, and resolved the ambiguity with joint semantics the follower's structure
can satisfy: a posture objective on fractions of flexion range, pooled onto the joints each finger
actuates. FlexoRT gave the highest posture correspondence on every hand with the glove, at the
same level on serial and coupled hands, while keeping fingertip motion, contact and continuity, at
the cost of a single forward pass. We hope the diagnosis, that retargeting should be supervised at
the level of joints and not only of tips, carries over to other learned mappings between hands
that differ in structure.

\bibliographystyle{IEEEtran}
\bibliography{refs}

@inproceedings{yin2025geort,
  title     = {Geometric Retargeting: A Principled, Ultrafast Neural Hand Retargeting Algorithm},
  author    = {Yin, Zhao-Heng and Wang, Changhao and Pineda, Luis and Bodduluri, Krishna and Wu, Tingfan and Abbeel, Pieter and Mukadam, Mustafa},
  booktitle = {IEEE/RSJ International Conference on Intelligent Robots and Systems (IROS)},
  year      = {2025},
  note      = {arXiv:2503.07541}
}

@article{malate2026smooth,
  title   = {Smooth Operator: A Real-Time Sampling-Based Algorithm for Kinematic Hand Retargeting},
  author  = {Malate, Robert Jomar and Bauer, Erik and Bacuieti, Norica and Charalambous, Stefanos and Nava, Elvis and Katzschmann, Robert K. and Forrai, Benedek},
  journal = {arXiv preprint arXiv:2607.07491},
  year    = {2026}
}

@inproceedings{handa2020dexpilot,
  title     = {DexPilot: Vision-Based Teleoperation of Dexterous Robotic Hand-Arm System},
  author    = {Handa, Ankur and Van Wyk, Karl and Yang, Wei and Liang, Jacky and Chao, Yu-Wei and Wan, Qian and Birchfield, Stan and Ratliff, Nathan and Fox, Dieter},
  booktitle = {IEEE International Conference on Robotics and Automation (ICRA)},
  pages     = {9164--9170},
  year      = {2020}
}

@inproceedings{qin2022dexmv,
  title     = {DexMV: Imitation Learning for Dexterous Manipulation from Human Videos},
  author    = {Qin, Yuzhe and Wu, Yueh-Hua and Liu, Shaowei and Jiang, Hanwen and Yang, Ruihan and Fu, Yang and Wang, Xiaolong},
  booktitle = {European Conference on Computer Vision (ECCV)},
  pages     = {570--587},
  year      = {2022}
}

@inproceedings{qin2023anyteleop,
  title     = {AnyTeleop: A General Vision-Based Dexterous Robot Arm-Hand Teleoperation System},
  author    = {Qin, Yuzhe and Yang, Wei and Huang, Binghao and Van Wyk, Karl and Su, Hao and Wang, Xiaolong and Chao, Yu-Wei and Fox, Dieter},
  booktitle = {Robotics: Science and Systems (RSS)},
  year      = {2023}
}

@article{ding2024bunny,
  title   = {Bunny-VisionPro: Real-Time Bimanual Dexterous Teleoperation for Imitation Learning},
  author  = {Ding, Runyu and Qin, Yuzhe and Zhu, Jiyue and Jia, Chengzhe and Yang, Shiqi and Yang, Ruihan and Qi, Xiaojuan and Wang, Xiaolong},
  journal = {arXiv preprint arXiv:2407.03162},
  year    = {2024}
}

@inproceedings{cheng2024opentv,
  title     = {Open-TeleVision: Teleoperation with Immersive Active Visual Feedback},
  author    = {Cheng, Xuxin and Li, Jialong and Yang, Shiqi and Yang, Ge and Wang, Xiaolong},
  booktitle = {Conference on Robot Learning (CoRL)},
  year      = {2024}
}

@article{nava2025mimicone,
  title   = {mimic-one: a Scalable Model Recipe for General Purpose Robot Dexterity},
  author  = {Nava, Elvis and Montesinos, V. and Bauer, Erik and Forrai, Benedek and Pai, J. and Weirich, S. and Gravert, S.-D. and Wand, P. and Polinski, S. and Grewe, B. F. and Katzschmann, Robert K.},
  journal = {arXiv preprint arXiv:2506.11916},
  year    = {2025}
}

@inproceedings{naughton2024respilot,
  title     = {ResPilot: Teleoperated Finger Gaiting via Gaussian Process Residual Learning},
  author    = {Naughton, Patrick and Cui, Jinda and Patel, Karankumar and Iba, Soshi},
  booktitle = {Conference on Robot Learning (CoRL)},
  year      = {2024}
}

@article{xin2026ako,
  title   = {Analyzing Key Objectives in Human-to-Robot Retargeting for Dexterous Manipulation},
  author  = {Xin, Chendong and Yu, Mingrui and Jiang, Yongpeng and Zhang, Zhefeng and Li, Xiang},
  journal = {IEEE Robotics and Automation Practice},
  year    = {2026}
}

@article{meattini2022review,
  title   = {Human to Robot Hand Motion Mapping Methods: Review and Classification},
  author  = {Meattini, Roberto and Suarez, Raul and Palli, Gianluca and Melchiorri, Claudio},
  journal = {IEEE Transactions on Robotics},
  volume  = {39},
  number  = {2},
  pages   = {842--861},
  year    = {2023}
}

@inproceedings{sivakumar2022telekinesis,
  title     = {Robotic Telekinesis: Learning a Robotic Hand Imitator by Watching Humans on YouTube},
  author    = {Sivakumar, Aravind and Shaw, Kenneth and Pathak, Deepak},
  booktitle = {Robotics: Science and Systems (RSS)},
  year      = {2022}
}

@article{umeyama1991least,
  title   = {Least-squares estimation of transformation parameters between two point patterns},
  author  = {Umeyama, Shinji},
  journal = {IEEE Transactions on Pattern Analysis and Machine Intelligence},
  volume  = {13},
  number  = {4},
  pages   = {376--380},
  year    = {1991}
}

@article{pearson1896regression,
  title   = {Mathematical Contributions to the Theory of Evolution. {III}. Regression, Heredity, and Panmixia},
  author  = {Pearson, Karl},
  journal = {Philosophical Transactions of the Royal Society of London. Series A},
  volume  = {187},
  pages   = {253--318},
  year    = {1896}
}

@inproceedings{todorov2012mujoco,
  title     = {MuJoCo: A physics engine for model-based control},
  author    = {Todorov, Emanuel and Erez, Tom and Tassa, Yuval},
  booktitle = {IEEE/RSJ International Conference on Intelligent Robots and Systems (IROS)},
  pages     = {5026--5033},
  year      = {2012}
}

@article{speeter1992transform,
  title   = {Transforming Human Hand Motion for Telemanipulation},
  author  = {Speeter, Thomas H.},
  journal = {Presence: Teleoperators and Virtual Environments},
  volume  = {1},
  number  = {1},
  pages   = {63--79},
  year    = {1992}
}

@inproceedings{griffin2000calibration,
  title     = {Calibration and Mapping of a Human Hand for Dexterous Telemanipulation},
  author    = {Griffin, Weston B. and Findley, Ryan P. and Turner, Michael L. and Cutkosky, Mark R.},
  booktitle = {ASME International Mechanical Engineering Congress and Exposition, Dynamic Systems and Control},
  pages     = {1145--1152},
  year      = {2000}
}

@article{gioioso2013synergies,
  title   = {Mapping Synergies From Human to Robotic Hands With Dissimilar Kinematics: An Approach in the Object Domain},
  author  = {Gioioso, Guido and Salvietti, Gionata and Malvezzi, Monica and Prattichizzo, Domenico},
  journal = {IEEE Transactions on Robotics},
  volume  = {29},
  number  = {4},
  pages   = {825--837},
  year    = {2013}
}

\end{document}